\documentclass[pdflatex,sn-mathphys-num]{sn-jnl}

\usepackage{graphicx}%
\usepackage{multirow}%
\usepackage{amsmath,amssymb,amsfonts}%
\usepackage{amsthm}%
\usepackage{mathrsfs}%
\usepackage[title]{appendix}%
\usepackage{xcolor}%
\usepackage{textcomp}%
\usepackage{manyfoot}%
\usepackage{booktabs}%
\usepackage{algorithm}%
\usepackage{algorithmicx}%
\usepackage{algpseudocode}%
\usepackage{listings}%

\theoremstyle{thmstyleone}%
\theoremstyle{thmstyletwo}%

\theoremstyle{thmstylethree}%

\begin{document}

\title[Article Title]{Awareness-Enabled Physics for Missing-Mechanism Discovery in Battery Ageing Dynamics}


\author[1]{\fnm{Wei} \sur{Li}}\email{wei.li@singaporetech.edu.sg}

\author*[1]{\fnm{Wei} \sur{Zhang}}\email{wei.zhang@singaporetech.edu.sg}

\author[2]{\fnm{Bei-er} \sur{Jia}}\email{beier.jia@ntu.edu.sg}

\affil*[1]{\orgdiv{Infocomm Technology Cluster}, \orgname{Singapore Institute of Technology}, \orgaddress{\street{1 Punggol Coast Road}, \city{Singapore}, \postcode{828608}, \country{Singapore}}}

\affil*[2]{\orgdiv{School of Materials Science and Engineering}, \orgname{Nanyang Technological University}, \orgaddress{\street{50 Nanyang Avenue}, \city{Singapore}, \postcode{639798}, \country{Singapore}}}


\abstract{Accurate prediction of battery ageing is limited not only by parameter uncertainty, but also by physical mechanisms that are absent from the governing model and progressively emerge during long-term operation. Existing physics-informed learning approaches generally operate within prescribed physical structures and therefore have limited capability to determine when and how those structures should evolve. Here we introduce an Awareness-enabled Associative Physics Network (A2PN), in which model mismatch generates node-wise Awareness across the electrochemical domain. The adaptive dynamics of Awareness provide the fundamental state through which the model senses structural insufficiency and initiates autonomous physical adaptation. On a slower cycle-level timescale, Awareness-induced physical evidence drives autonomous competition among candidate mechanisms and enables cognition of the dominant ageing process, while information accumulated from multiple batteries is progressively consolidated into transferable cross-battery memory. Without prescribing the evolution of the missing degradation source a priori, the resulting electrochemical model generalizes across batteries with terminal SoH spanning approximately 0.8 to 0.2. Using only the first 100 cycles for initialization, the A2PN reproduces the subsequent SoH trajectories of 47 validation batteries with a mean prediction error of 0.016. Finally, deployment on a resource-constrained edge platform demonstrates the feasibility of online operation. These results establish a pathway towards physical models that can sense their own insufficiency, autonomously identify missing ageing mechanisms and progressively evolve their governing representation during operation.}




\maketitle

\section{Introduction}\label{sec1}

The integration of artificial intelligence with physical modelling is changing how complex systems are simulated, identified and controlled. Physics-informed neural networks, neural operators, differentiable simulators and digital twins have increasingly connected data-driven learning with governing equations, conservation laws and numerical models, enabling improved inverse modelling, parameter estimation and computational efficiency \cite{Raissi2019,Karniadakis2021,Lu2021,Li2021,Newbury2024,Sharma2022,Willard2023}. Despite their different formulations, most physics-guided surrogate approaches share a common premise: the physical structure that should govern the system is already known \cite{Karniadakis2021,Willard2023}. Learning is commonly used to estimate unknown parameters, accelerate a prescribed simulator or correct its outputs. In parallel, data-driven equation-discovery methods have demonstrated that governing relations can be extracted from observations through symbolic regression, sparse identification and interpretable latent representations \cite{Schmidt2009,Brunton2016,Cranmer2020}. These approaches substantially broaden the role of data in scientific discovery, but typically seek a mathematical representation directly from observations rather than determining how a localized missing mechanism should be incorporated into an existing multiphysics description. This distinction becomes important when model inadequacy originates not from parameter uncertainty but from structural incompleteness. In an evolving physical system, a mechanism that is initially negligible may progressively emerge and eventually dominate the system response. The resulting residual can no longer be removed by simply recalibrating the existing model. A more general form of physical intelligence requires the capability not only to learn within a known model, but also to recognize when that model has become insufficient and determine how its physical description should evolve.
\begin{figure}[!htbp]
\centering
\includegraphics[width=1\textwidth]{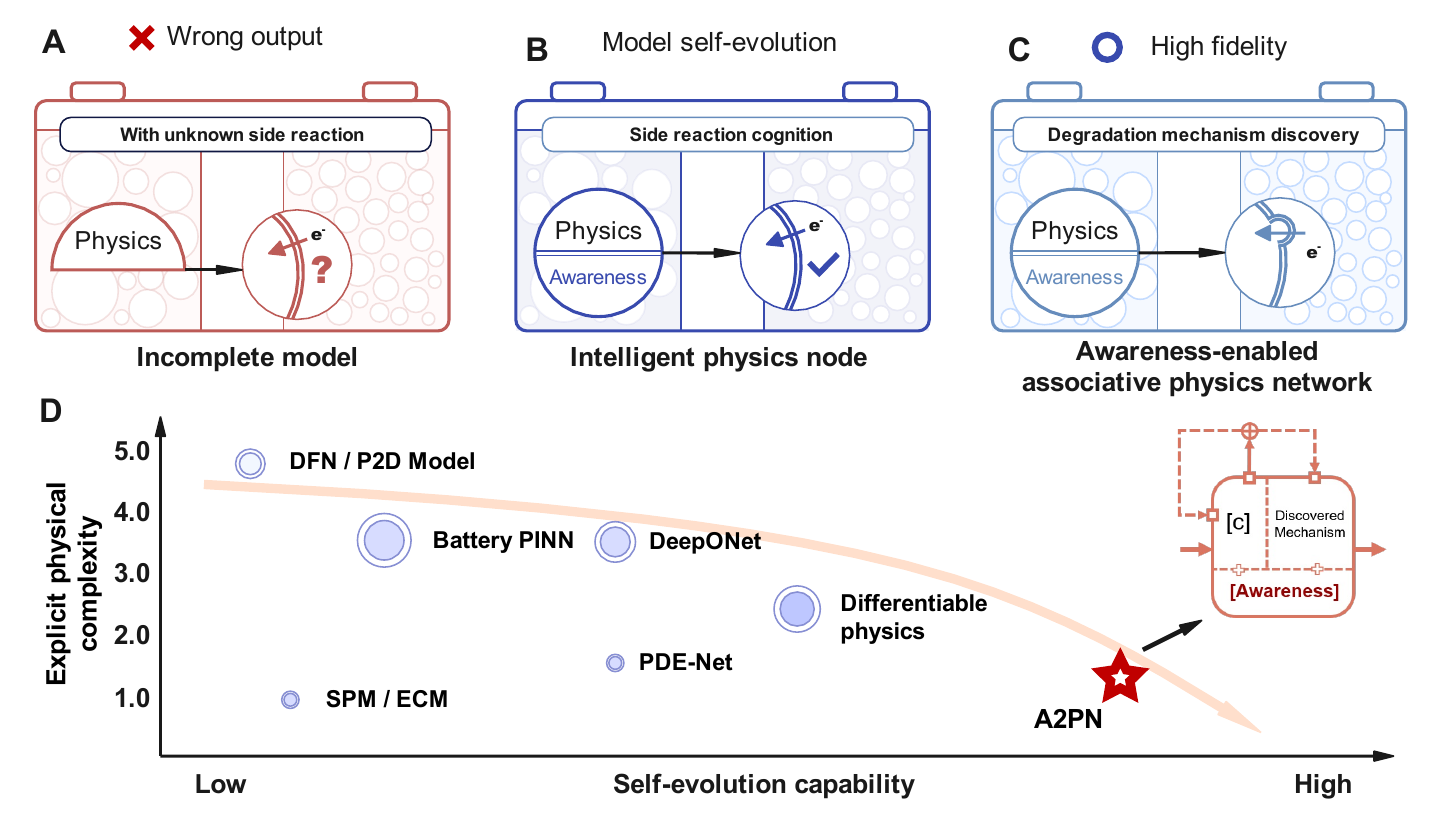}
\caption{\textbf{Conceptual overview of awareness-enabled physics.}
\textbf{A}, Conventional physical models become incomplete when previously unrepresented degradation mechanisms emerge.
\textbf{B}, Awareness enables physical nodes to recognize model insufficiency and initiate mechanism cognition.
\textbf{C}, Associative interactions consolidate persistent evidence into mechanism memory, enabling physical-model self-evolution.
\textbf{D}, Conceptual comparison of modelling paradigms in explicit physical complexity and self-evolution capability.}
\label{Overview_A2PN}
\end{figure}

Battery ageing represents a particularly relevant example of such structural incompleteness. Long-term degradation results from coupled diffusion, reaction kinetics, resistance evolution and parasitic processes, whose relative importance varies continuously with operating history and battery state \cite{Vetter2005,Barre2013,Edge2021,OKane2022}. Physics-based electrochemical models can resolve these processes with considerable interpretability, but their predictive capability depends strongly on which degradation mechanisms and interactions are prescribed beforehand \cite{Doyle1993,Safari2011,OKane2022}. A physical model may consequently reproduce early ageing while progressively losing fidelity when an unrepresented degradation source emerges, particularly around the nonlinear acceleration and knee behaviour of the state-of-health (SoH) trajectory \cite{Attia2022}. Data-driven models can successfully capture lifetime-level degradation signatures and reduce prediction error \cite{Severson2019}, while recent physics-informed battery models further improve degradation-mode estimation by combining simulated physics with experimental observations \cite{Thelen2022,Navidi2024}. However, such corrections do not necessarily reveal where the physical description fails or which electrochemical process should be added to the governing model. Conversely, prescribing multiple candidate degradation equations beforehand preserves physical interpretation but assumes that the relevant missing mechanisms are already included in the model vocabulary \cite{Birkl2017,Edge2021,OKane2022}. The more fundamental problem is how a physical model can interpret its own mismatch: whether an observed residual can be localized within the electrochemical domain, associated with candidate physical processes and, when repeatedly supported by observations, consolidated into an additional source rather than treated as an arbitrary output correction. Such capability requires a transition from parameter learning to mechanism cognition, while retaining sufficient physical constraints to prevent unrestricted data-driven fitting.

To move beyond parameter adjustment and direct residual correction, we introduce an Awareness-enabled Associative Physics Network (A2PN) that enables an incomplete physical model to interpret persistent discrepancies and progressively extend its physical description (Fig.~\ref{Overview_A2PN}). Rather than treating model mismatch as an empirical error to be fitted, A2PN converts residual evidence into node-wise awareness distributed across the electrochemical domain. This awareness activates physically admissible mechanism responses, which compete and are progressively consolidated into cross-battery memory. The resulting memory provides both a mechanism-resolved representation of model insufficiency and a basis for forming an additional degradation contribution whose spatial and temporal characteristics emerge from accumulated ageing evidence rather than from a prescribed correction profile. We evaluate this capability at three successive levels: whether an incomplete electrochemical model can autonomously form persistent mechanism memory, whether the learned internal states remain aligned with controlled physical abnormalities, and whether the resulting missing-physics representation can be transferred across batteries to close long-term nonlinear ageing dynamics. Together, these results establish a route towards physical models that can not only operate within prescribed governing structures, but also recognize persistent structural insufficiency and progressively incorporate missing physical descriptions as system dynamics evolve.

\section{Results}\label{sec2}

\subsection{Autonomous learning of electrochemical mechanisms}
\label{sec2}

\begin{figure}[!htbp]
\centering
\includegraphics[width=1\textwidth]{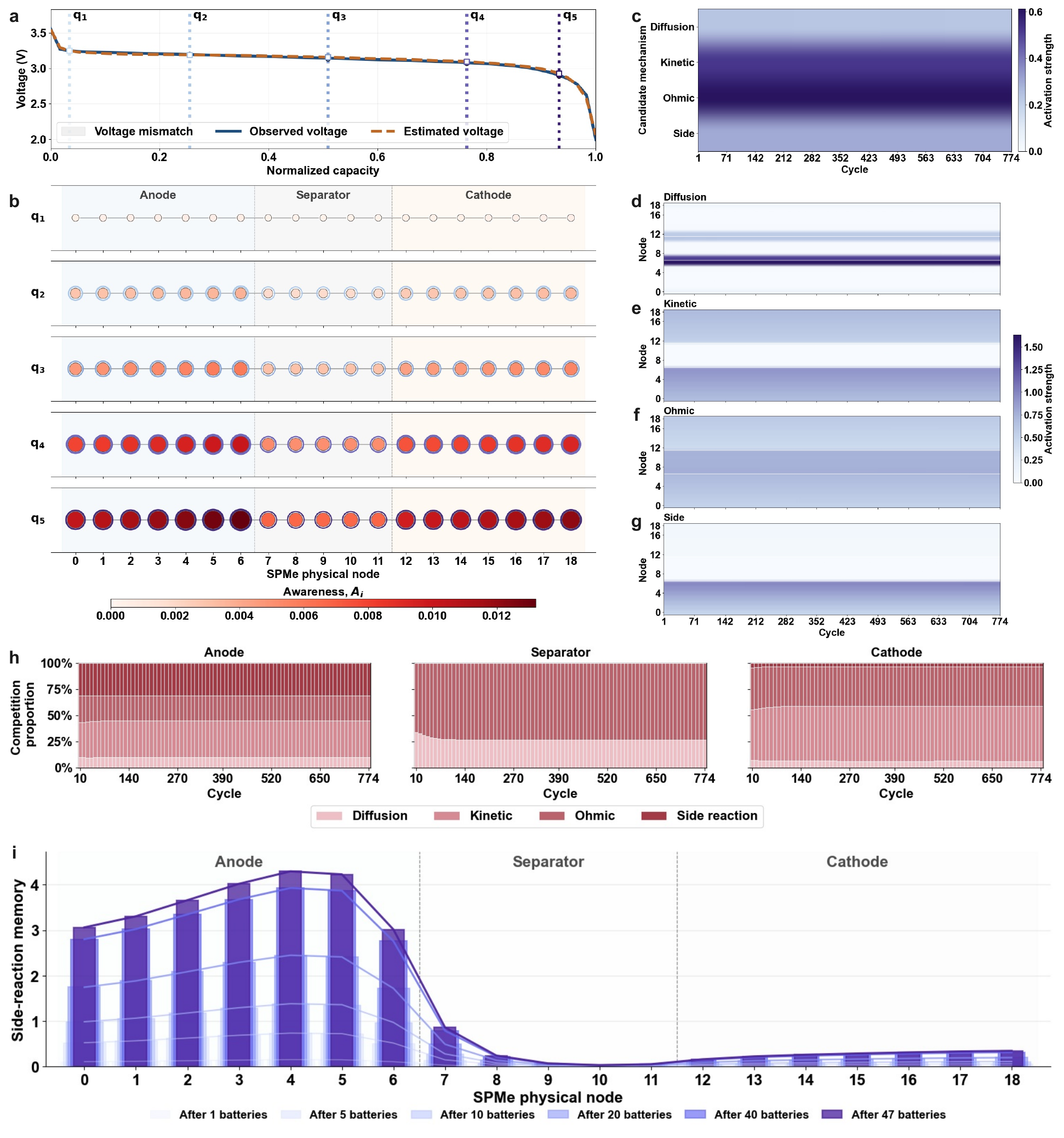}
\caption{The holistic mechanism of the Awareness-enabled Associative Physics Network model. \textbf{a,} Evolution of the voltage mismatch between the observed and nominal-model responses along normalized capacity. \textbf{b,} Residual-driven awareness distributions over the 19 SPMe physical nodes spanning the anode, separator and cathode. \textbf{c,} Cycle-dependent response strengths of the four candidate mechanisms, including diffusion, kinetic, ohmic and side reaction. \textbf{d-g,} Node-resolved response maps of diffusion (\textbf{d}), kinetic(\textbf{e}), ohmic (\textbf{f}) and side reaction (\textbf{g}) over the ageing cycles. \textbf{h,} Relative competition proportions of the four candidate mechanisms within the anode, separator and cathode domains.
\textbf{i,} Evolution of the cross-battery side-reaction memory over the 19 physical nodes after successive training-battery updates. The memory is progressively consolidated across batteries and develops a non-uniform spatial distribution within the physically admissible anode domain.}
\label{Mechanism_PB}
\end{figure}

An incomplete physical model does not directly reveal why its prediction becomes inaccurate. The same terminal-voltage mismatch may originate from transport limitation, reaction kinetics, resistance change or an unrepresented degradation process. The first task of the A2PN is not to immediately correct the residual, but to translate the observed mismatch into physically structured evidence. Figure~\ref{Mechanism_PB} follows this process from the emergence of model error to the formation of persistent electrochemical memory.

The mismatch between the nominal physical model and the observed voltage response develops progressively with ageing (Fig.~\ref{Mechanism_PB}a). Five representative states, $q_1$--$q_5$, capture this evolution from an early stage with limited deviation to a late stage where the voltage discrepancy becomes pronounced. The mismatch is particularly evident towards the end of the voltage trajectory, indicating that the original model gradually loses its ability to describe the evolving electrochemical state. Importantly, this residual is used only as the trigger of the cognition process rather than being directly added back to the model as an empirical correction.

The corresponding spatial response is shown in Fig.~\ref{Mechanism_PB}b. Increasing model mismatch produces progressively stronger node-wise awareness over the anode, separator and cathode domains. The awareness remains weak at $q_1$ and becomes clearly activated towards $q_4$ and $q_5$, while its spatial magnitude varies among different physical nodes. This behaviour converts a global voltage discrepancy into a distributed representation of model insufficiency. At this stage, however, the awareness $A_i$ only indicates where the current physical description becomes inadequate; it does not yet assign the error to a specific electrochemical mechanism.

Mechanistic information emerges after this awareness is projected back to the physical state. Figures~\ref{Mechanism_PB}c--g show the resulting responses of the candidate diffusion, kinetic, ohmic and side-source channels. Their activation strengths evolve differently with ageing, despite originating from the same residual-driven awareness. Figure~\ref{Mechanism_PB}c summarizes the global evolution of the candidate mechanisms, whereas Figs.~\ref{Mechanism_PB}d--g resolve their node-wise distributions throughout the ageing process. The kinetic and ohmic channels develop increasingly strong responses over the later cycles, while diffusion and side-source channels exhibit distinct spatial and temporal patterns. The model mismatch is no longer represented as a single numerical error, but as a set of mechanism-dependent physical responses.

This differentiation is further refined through competition among the candidate electrochemical processes. As shown in Fig.~\ref{Mechanism_PB}h, the relative contributions of diffusion, kinetic, ohmic and side-source responses evolve continuously with cycle number and differ across the anode, separator and cathode. These differences partly reflect the predefined physical domain grammar: electrode kinetic processes are not defined in the separator, and the side-source candidate is only physically admissible in the anode. Within these basic physical constraints, however, the competition fractions are not manually prescribed. Their evolution arises from the response of each candidate process to the awareness-induced physical perturbation.

The competition remains distributed rather than collapsing immediately onto a single mechanism. This is particularly relevant to battery ageing, where an observed voltage deviation can contain information from multiple simultaneously evolving electrochemical processes. The A2PN retains competing explanations while the available evidence remains transient. Only mechanisms repeatedly supported over time are allowed to form persistent memory.

This transition from instantaneous response to accumulated physical knowledge is shown in Fig.~\ref{Mechanism_PB}i. The side-source memory is initially weak after only a small number of training batteries, but a reproducible spatial distribution gradually emerges as information from additional batteries is incorporated. The local evidence is first accumulated in $h_{i,k}$ and then consolidated into the slower cross-battery memory $H_{i,k}$, preventing the behaviour of one individual cell from immediately defining a mature missing mechanism.

A notable result is the non-uniform spatial distribution of the final side-source memory. The A2PN imposes only the basic electrochemical admissibility of the side-source operator, without prescribing its detailed spatial organization within the negative-electrode domain. In particular, no anode--separator-interface amplification or predefined spatial weighting is introduced. Nevertheless, the mature memory develops a clear preference towards the separator-facing region of the anode, with the memory strength decreasing rapidly away from this region (Fig.~\ref{Mechanism_PB}i). The resulting spatial organization emerges from accumulated residual-driven evidence rather than from an imposed interface profile.

Figure~\ref{Mechanism_PB} consequently shows a complete transition from model mismatch to electrochemical memory. The residual first generates spatial awareness, the awareness activates different physical responses, candidate mechanisms compete according to their operator behaviour, and only repeatedly supported information is consolidated across batteries. This sequence is central to the A2PN because it separates missing-mechanism formation from direct residual fitting. The resulting internal state is physically structured, but its physical validity still needs to be tested against a situation in which the true source of the mismatch is known. Controlled abnormal electrochemical parameters are introduced next to determine whether the A2PN can identify the mechanism that actually caused the model deviation.

\subsection{Identification of anomalous electrochemical parameters}
\label{sec2}

\begin{figure}[h]
\centering
\includegraphics[width=1\textwidth]{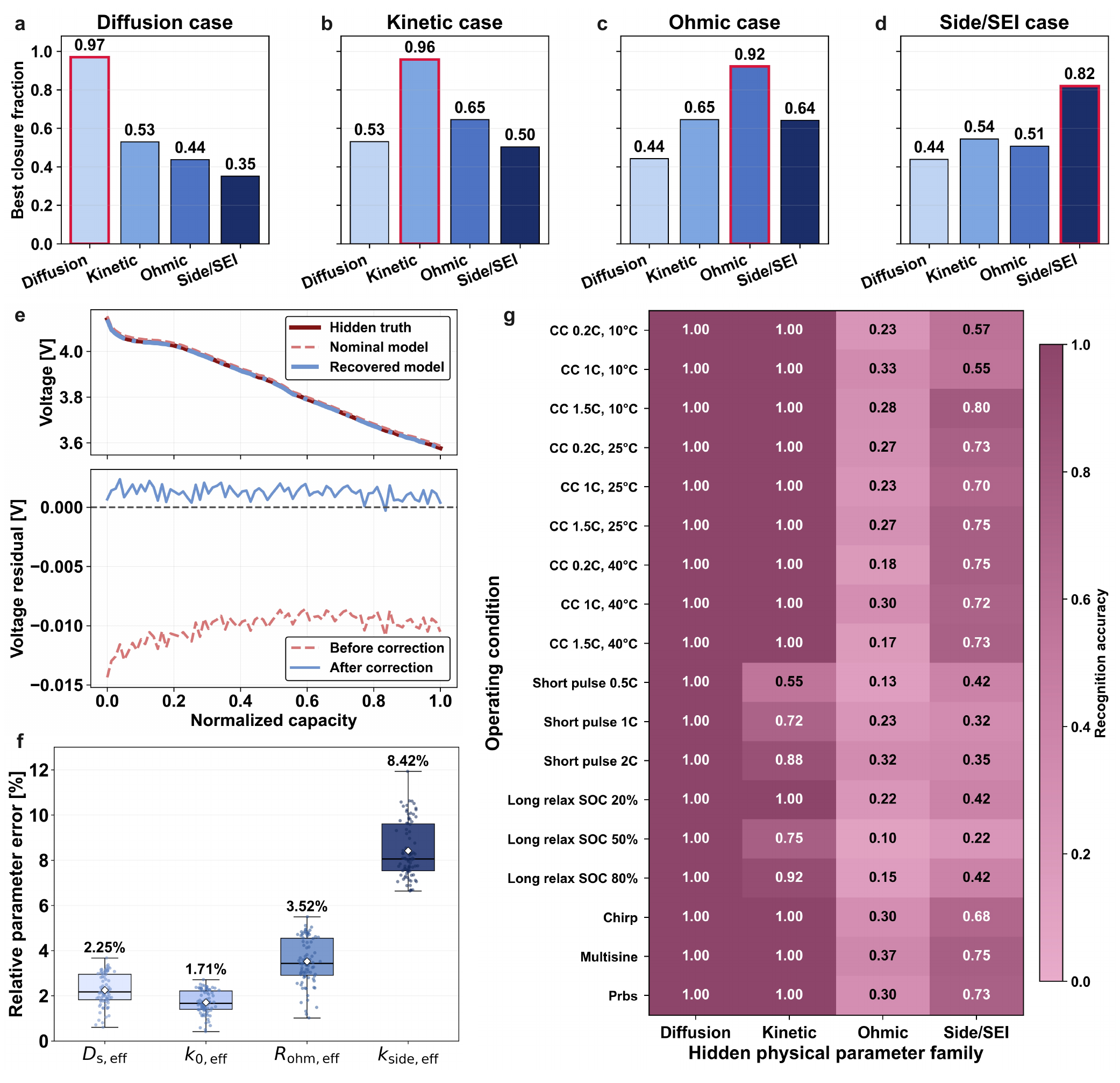}
\caption{\textbf{Physical validation of A2PN under controlled electrochemical perturbations.}
\textbf{a--d}, Mechanism residual reduction fractions under independently imposed diffusion, kinetic, ohmic and side/SEI abnormalities.
\textbf{e}, Recovery of the hidden voltage response and corresponding residual after A2PN correction.
\textbf{f}, Relative errors of the recovered diffusion, kinetic, ohmic and side-reaction parameters.
\textbf{g}, Mechanism-recognition accuracy across different temperatures, current rates and dynamic excitation conditions.}
\label{Pybamm_PB}
\end{figure}

The mechanism states learned by the A2PN are meaningful only if they respond consistently to the physical process responsible for the observed mismatch. This correspondence is examined in Fig.~\ref{Pybamm_PB} using controlled electrochemical abnormalities. The four mechanism families are selected because they represent the principal dynamical parameter classes in the adopted reduced-order electrochemical model, spanning solid-state diffusion, interfacial reaction kinetics, ohmic transport, and side/SEI-related degradation. More detailed microscopic sub-processes are not introduced here, as the purpose of this analysis is to evaluate mechanism-level discrimination within a compact and physically interpretable operator space rather than to exhaustively resolve all electrochemical pathways. Diffusion, kinetic, ohmic and side/SEI-related parameters are perturbed independently, creating four cases in which the hidden cause of model error is known before the A2PN performs its identification.

A clear mechanism-dependent response is observed in Figs.~\ref{Pybamm_PB}a--d. When the diffusion process is perturbed, the diffusion channel provides the largest residual reduction fraction, reaching approximately $0.97$. A kinetic abnormality is predominantly attributed to the kinetic channel, with a corresponding residual reduction fraction of approximately $0.96$. Similarly, the ohmic case produces a dominant ohmic response of approximately $0.92$. The side/SEI perturbation is more difficult to distinguish from the other electrochemical processes, but the side-source channel still provides the largest residual reduction fraction, reaching approximately $0.82$. The dominant A2PN response agrees with the electrochemical parameter family that was actually changed in all four controlled cases.

This diagonal correspondence is important because the different abnormalities are not identified from explicitly supplied mechanism labels during the cognition process. The A2PN observes the resulting model mismatch and evaluates how that mismatch propagates through the predefined electrochemical operator space. The strongest response then emerges from the candidate process most consistent with the residual-induced physical change. The mechanism channels are not merely latent variables introduced for representation; their responses remain aligned with controlled changes in the underlying physical model.

The identified mechanism must also be able to restore the physical output affected by the hidden abnormality. Figure~\ref{Pybamm_PB}e compares the hidden-truth voltage profile with the nominal and A2PN-recovered responses. The nominal model shows a persistent deviation from the hidden physical trajectory, whereas the recovered model closely follows the reference response over the complete normalized capacity range. The corresponding voltage residual is substantially reduced after correction and changes from a systematic offset to small fluctuations around zero. Thus, the A2PN does not only assign the mismatch to a candidate mechanism but also produces a correction capable of recovering the resulting electrical behaviour.

The quantitative accuracy of parameter recovery is summarized in Fig.~\ref{Pybamm_PB}f. The relative errors are approximately 2.25\% for $D_{s,\mathrm{eff}}$, 1.71\% for $k_{0,\mathrm{eff}}$, 3.52\% for $R_{\mathrm{ohm}}$ and 8.42\% for $K_{\mathrm{side,eff}}$. Diffusion, kinetic and ohmic abnormalities can be recovered with relatively small parameter errors, whereas the side-related term remains less quantitatively identifiable.

The difference between these errors also reveals the unequal observability of electrochemical processes from terminal measurements. Variations in diffusion, reaction kinetics and ohmic resistance produce relatively distinct voltage responses under the tested conditions, whereas the influence of side reactions partially overlaps with other degradation effects. The larger error of $K_{\mathrm{side,eff}}$ is consistent with the information contained in the available electrical response. Rather than forcing equal identification confidence across all candidate mechanisms, the A2PN preserves this mechanism-dependent distinction.

The generality of the identification process is further evaluated across a broader range of operating conditions (Fig.~\ref{Pybamm_PB}g). The tests cover different constant-current rates and temperatures together with short-pulse, long-relaxation, chirp, multisine and pseudorandom binary sequence excitations. Diffusion abnormalities remain consistently identifiable across most conditions, and kinetic abnormalities also retain high recognition accuracy over a broad operating range. Ohmic and side/SEI abnormalities exhibit stronger dependence on the excitation profile, particularly under conditions where their voltage signatures are less distinguishable from other processes.

This operating-condition dependence provides additional information beyond conventional parameter fitting. The recognition map reveals not only which electrochemical parameter is abnormal, but also under which excitation the corresponding mechanism becomes observable. Broadband or sufficiently informative excitation generally provides stronger differentiation, whereas some short-pulse and relaxation conditions retain ambiguity among mechanisms. The A2PN does not assume universal identifiability from arbitrary data; its recognition capability follows the physical information exposed by the operating condition.

Taken together, Fig.~\ref{Pybamm_PB} establishes the connection between the internal cognition process in Fig.~\ref{Mechanism_PB} and actual electrochemical abnormalities. Controlled perturbations consistently activate the corresponding mechanism families, the recovered parameters reproduce the hidden voltage behaviour, and the recognition accuracy remains physically dependent on the available excitation. The A2PN can distinguish whether a model mismatch is more consistent with diffusion, kinetic, ohmic or side-related change within its predefined electrochemical grammar.

Real battery ageing introduces an additional difficulty. The missing contribution is not only unknown but also evolves throughout battery life. Identifying that an additional side-like process is required does not by itself close the ageing model. Its magnitude and lifetime evolution must also be formed from the accumulated memory. This transition from mechanism identification to continuous intelligent-model operation is examined in Fig.~\ref{Validation_PB}.

\subsection{Long-term operation of the self-evolving physics model}
\label{sec2}

\begin{figure}[h]
\centering
\includegraphics[width=1\textwidth]{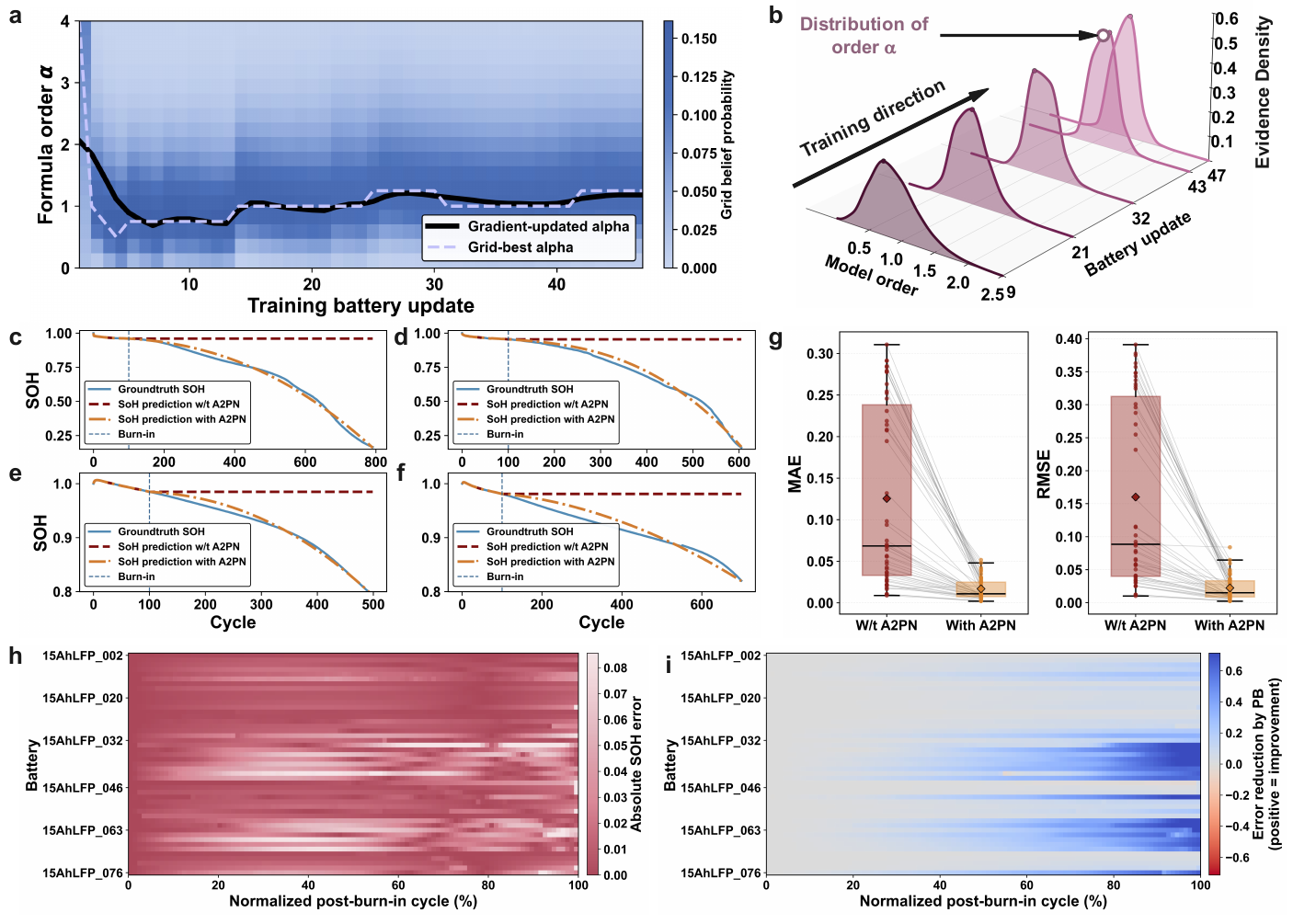}
\caption{\textbf{Long-term ageing closure enabled by the learned missing degradation source.}
\textbf{a}, Cross-battery evolution of the learned effective order $\alpha$ compared with the grid-search optimum.
\textbf{b}, Evolution of the $\alpha$ distribution as physical evidence accumulates across training batteries.
\textbf{c--f}, Representative SoH trajectories predicted by the nominal model and A2PN across batteries with different ageing behaviours.
\textbf{g}, Battery-level MAE and RMSE before and after incorporating the learned missing degradation source.
\textbf{h}, Absolute SoH prediction errors across held-out batteries over the normalized post-burn-in ageing period.
\textbf{i}, Evolution of the A2PN-induced ageing correction across held-out batteries after the burn-in boundary.}
\label{Validation_PB}
\end{figure}

The electrochemical memory formed by the A2PN provides information about the missing physical contribution, but its ageing dynamics are not prescribed beforehand. A fixed or conventional integer-order source would impose another manual assumption on how the newly identified mechanism develops with cycle number. The final stage of the A2PN allows the effective dynamical order $\alpha$ of the additional degradation source $j_{\mathrm{add}}$ to be learned from long-term ageing behaviour.

The evolution of $\alpha$ during cross-battery learning is shown in Fig.~\ref{Validation_PB}a. The identified order changes substantially during the first several training-battery updates, reflecting the limited information available at the early stage. As more batteries contribute to the learned degradation memory, the gradient-updated $\alpha$ progressively approaches the independently evaluated grid-search optimum and becomes increasingly stable. Notably, the converged region does not simply correspond to a predetermined integer order, indicating that the missing ageing contribution is better represented by a continuously adjustable effective dynamics.

Figure~\ref{Validation_PB}b provides a complementary view of this process. The distributions of $\alpha$ are relatively broad during the early battery updates and gradually shift towards a more concentrated region as training proceeds. The narrowing of the distribution indicates that the source dynamics become increasingly constrained by common information extracted from multiple ageing trajectories. Thus, the A2PN learns not only a spatial mechanism memory but also a reusable temporal description of how the resulting missing source develops with battery life.

The effect of the learned source is directly visible in representative ageing trajectories (Figs.~\ref{Validation_PB}c--f). The selected batteries span markedly different degradation depths, with terminal SoH values ranging from approximately 0.16 to 0.82 and cycle lives of approximately 500--800 cycles. In each case, the nominal physical model describes the early ageing stage reasonably well but increasingly departs from the measured $\mathrm{SoH}$ trajectory after the burn-in region. The principal discrepancy appears as an inability to reproduce the late-stage curvature and accelerated degradation rather than as a constant offset.

The A2PN correction becomes active precisely in this region. Immediately after burn-in, the predicted trajectory with A2PN remains close to that of the nominal physical model because the contribution from the missing degradation source is still limited. As ageing proceeds, the effect of $j_{\mathrm{add}}$ progressively increases and changes the evolution of the predicted $\mathrm{SoH}$, allowing the model to follow the observed nonlinear decline and knee behaviour. The correction modifies the ageing dynamics rather than uniformly shifting the entire SoH trajectory.

This distinction is central to the intelligent operation of the model. The A2PN does not simply infer an empirical error curve for each battery. The mature cross-battery mechanism memory is learned from the training population and subsequently reused, while the additional source evolves along the ageing process according to the learned physical representation. The same mechanism structure can produce different trajectory corrections for batteries with different lifetimes because the missing degradation contribution develops differently along their individual states.

The population-level performance in Fig.~\ref{Validation_PB}g confirms that this behaviour is not restricted to the four representative examples. Across the 47 held-out batteries, the mean absolute SoH prediction error decreases from approximately 0.125 for the nominal physical model to 0.016 after incorporating the A2PN, corresponding to an improvement of approximately 87\%. The mean RMSE is similarly reduced from 0.160 to 0.022. Importantly, the improvement is accompanied by a substantial contraction of the cross-battery error distribution, with the standard deviation of the battery-level MAE decreasing from 0.108 to 0.013, corresponding to an approximately 88\% reduction in prediction dispersion. The A2PN reduces the MAE for 46 of the 47 batteries and the RMSE for all 47 batteries, indicating that the learned missing-physics representation captures a recurrent ageing feature rather than a correction specific to a limited subset of trajectories.

The complete distribution of prediction error is shown in Fig.~\ref{Validation_PB}h. Each row corresponds to one held-out battery and the horizontal coordinate represents the normalized post-burn-in ageing period. Across the 4,747 battery--lifetime evaluation points, 73.9\% of the absolute SoH errors remain below 0.02 and 93.0\% remain below 0.05 after incorporating the learned missing source. The improvement becomes particularly pronounced during late-stage ageing: over the final 25\% of the normalized post-burn-in lifetime, the mean absolute error decreases from 0.265 for the nominal model to 0.019 with A2PN, corresponding to a reduction of approximately 92.7\%. The remaining larger errors are concentrated in a small number of cells near the end of life, where degradation becomes most nonlinear and cell-to-cell variability is strongest, rather than forming a common high-error region across the population.

Figure~\ref{Validation_PB}i further reveals how the A2PN modifies the nominal physical trajectory during operation. The A2PN-induced correction is generally small near the burn-in boundary and becomes progressively stronger as ageing proceeds. Its magnitude and detailed evolution vary across batteries rather than following a fixed universal profile. This behaviour is consistent with the intended missing-source interpretation: when the original physical model remains sufficient, only a limited correction is required; when the unrepresented degradation process becomes increasingly important, the contribution of the learned source grows accordingly.

The temporal structure observed in Figs.~\ref{Validation_PB}h,i also distinguishes the A2PN from a conventional bias correction. The improvement does not originate from globally translating or rescaling the original ageing curve. Instead, the correction develops primarily in the region where the nominal physical model begins to lose its ability to reproduce the ageing dynamics. The A2PN acts as an extension of the original physical model rather than as a replacement for it.

Figure~\ref{Validation_PB} completes the missing-mechanism learning process. The spatial and mechanism-resolved memory formed from residual evidence is converted into an additional degradation source $j_{\mathrm{add}}$, while the effective order $\alpha$ determines how that source evolves throughout battery ageing. The resulting model captures late-stage nonlinear degradation that is absent from the nominal physical description and retains this capability across batteries with substantially different ageing trajectories.

The three Results figures consequently represent successive levels of physical intelligence. Figure~\ref{Mechanism_PB} shows how an observed mismatch is autonomously transformed into spatial awareness, mechanism competition and persistent electrochemical memory. Figure~\ref{Pybamm_PB} demonstrates that these internal mechanism states correspond to controlled abnormalities in the underlying electrochemical parameters. Figure~\ref{Validation_PB} then shows how the learned memory is converted into an evolving degradation source and incorporated into long-term model operation. The A2PN moves beyond parameter calibration or direct residual correction by allowing an incomplete physical model to recognize persistent insufficiency, associate it with a physically interpretable mechanism and form a reusable extension of its original ageing dynamics.

\section{Methods}

\subsection{Model dynamics for A2PN}
\label{sec:pb_method}

The A2PN is introduced as a residual-to-physics
translation layer that enables an incomplete electrochemical model to evolve
in response to persistent discrepancies between model predictions and battery
observations. Rather than directly learning a black-box residual correction,
the A2PN translates the residual into a sequence of physically constrained
internal states, including awareness, mechanism competition, memory
consolidation, and ultimately a missing degradation source.

The baseline physical model and the associated residual are written as

\begin{equation}
\widehat{\mathbf{y}}_t
=
\mathcal{G}
\left(
\mathbf{x}_t;
\boldsymbol{\theta}_0
\right),
\qquad
\mathbf{r}_t
=
\mathbf{y}_t-\widehat{\mathbf{y}}_t ,
\label{eq:physical_residual}
\end{equation}

where $\mathbf{x}_t$ denotes the physical state,
$\boldsymbol{\theta}_0$ contains the nominal physical parameters,
and $\mathbf{r}_t$ represents the discrepancy between the measured and
predicted observables.

The residual is first transformed into a distributed awareness state over the
physical domain according to

\begin{equation}
\frac{\mathrm{d} A_i}{\mathrm{d} t}
=
-\lambda_A A_i
+
\eta_V S_i^{(V)}
\left|r_t^{(V)}\right|
+
D_A
\sum_{j\in\mathcal{N}(i)}
\left(
A_j-A_i
\right),
\label{eq:awareness_dynamics}
\end{equation}

where $A_i$ denotes the awareness of physical node $i$,
$\lambda_A$ controls awareness decay,
$\eta_V$ determines the residual-driven excitation,
$S_i^{(V)}$ represents the sensitivity of node $i$ to the voltage residual,
and $D_A$ governs the propagation of awareness between neighbouring physical
nodes.

The awareness state activates physically admissible operator variations,
which subsequently compete within a predefined physical operator vocabulary
$\mathcal{K}$. The competition dynamics are described by

\begin{equation}
\frac{\mathrm{d} p_{i,k}}{\mathrm{d} t}
=
\alpha_p g_i S_{i,k}
-
\beta_p p_{i,k}
-
\chi_p p_{i,k}
\sum_{\substack{m\in\mathcal{K}\\m\neq k}}
p_{i,m},
\label{eq:competition_dynamics}
\end{equation}

where $p_{i,k}$ is the competition state of mechanism $k$ at node $i$,
$g_i$ represents the awareness-induced physical activation,
and $S_{i,k}$ quantifies the response of the corresponding physical operator.
The coefficients $\alpha_p$, $\beta_p$, and $\chi_p$ govern evidence
accumulation, decay, and lateral competition, respectively.

Transient competition evidence is further consolidated into
mechanism-resolved physical memory,

\begin{equation}
\frac{\partial h_{i,k}}{\partial t}
=
-\lambda_h h_{i,k}
+
\eta_h p_{i,k}
+
D_h
\sum_{j\in\mathcal{N}(i)}
\left(
h_{j,k}-h_{i,k}
\right),
\label{eq:memory_dynamics}
\end{equation}

where $h_{i,k}$ denotes the memory associated with mechanism $k$ at node $i$.
Here, $\lambda_h$, $\eta_h$, and $D_h$ control memory decay, memory writing,
and spatial memory propagation, respectively. Persistent physical evidence is accumulated over time rather than being immediately converted into
a new model term.

Once the memory associated with a missing degradation process is sufficiently
consolidated, it is converted into an additional source
$j_{\mathrm{add}}$. Its long-term evolution is represented by an effective
fractional-order dynamics,

\begin{equation}
D_n^{\alpha}j_{\mathrm{add}}
=
C,
\qquad
\alpha\in[0,4],
\label{eq:fractional_source_dynamics}
\end{equation}

where $D_n^{\alpha}$ denotes the effective fractional-order derivative with
respect to cycle number $n$, and $\alpha$ determines the temporal morphology
of the discovered degradation source.

The definitions of the awareness-induced activation $g_i$, operator evidence
$S_{i,k}$, mechanism activation, cross-battery memory consolidation,
construction of $j_{\mathrm{add}}$, and optimization of the fractional order
$\alpha$ are provided in Supplementary.

\subsection{Battery ageing experiments} A total of 76 commercial 15-Ah lithium iron phosphate (LFP) cells were subjected to long-term cycling tests to construct the ageing dataset used in this study. Detailed information on the individual cells and their ageing trajectories is provided in the Supplementary Information. Charge–discharge cycling was performed using a Neware CE-6016A-5V300A-H battery testing system (Neware Technology, Shenzhen, China), providing 16 independently controlled channels. The system supports a voltage range of 0–5 V during charging and 1.5–5 V during discharging, with current ranges extending from 0.375 to 300 A. Both voltage and current measurements have an accuracy of ±0.05\% of full scale and 24-bit resolution. Cell temperature was controlled using a Neware MGDW-series environmental chamber, in which temperature regulation is implemented through anti-windup PID control and forced-air circulation to maintain a spatially uniform thermal environment.

\subsection{Cross-battery learning and held-out evaluation} \label{sec:Model parameters} The batteries were separated into training and held-out evaluation sets before cross-battery learning. All mechanism-resolved memory and the effective order $\alpha$ were learned exclusively from the training batteries and were subsequently frozen for held-out evaluation. For each held-out battery, only measurements available within the predefined burn-in window were used to initialize the ageing state and the magnitude of the additional source. No future SoH observations from the held-out trajectory were used to optimize $\alpha$, the cross-battery mechanism memory, or the source morphology during post-burn-in prediction. The post-burn-in results represent forward prediction using a previously learned missing-physics representation rather than retrospective trajectory fitting.

\subsection{Computational implementation and edge validation} \label{sec:implementation} All models were implemented in Python. Model development, parameter configuration and comparative experiments were primarily conducted on a workstation equipped with an NVIDIA RTX A3500 GPU, providing a consistent computational environment for training and evaluation. To examine whether the proposed awareness-enabled physics framework can operate under resource-constrained conditions, the trained A2PN was further deployed and evaluated on a Raspberry Pi Zero 2 W equipped with a 1-GHz quad-core 64-bit Arm Cortex-A53 processor and 512-MB SDRAM. The same network structure, awareness propagation and mechanism-memory operations were retained on the edge platform without structural simplification. Long-term battery ageing inference was subsequently executed on both the workstation and the edge device to verify the computational portability of the proposed framework.

\section{Conclusion}
\label{sec13}

We develop an Awareness-enabled Associative Physics Network that enables electrochemical models to adapt their internal physical representation when existing governing structures become insufficient to explain observed battery behaviour. Rather than treating model--measurement discrepancies as residuals to be directly fitted, the proposed framework converts persistent discrepancies into mechanism-specific awareness, competition and memory, allowing physically meaningful abnormalities to be distinguished among diffusion, kinetic, ohmic and degradation-related processes. Through this process, a previously unrepresented degradation contribution can emerge as an explicit source term and evolve with battery ageing, providing a physically structured closure for long-term prediction.

Across diverse battery cells, the learned source captures nonlinear ageing trajectories while preserving the governing electrochemical relationships and maintaining a compact trainable architecture. The resulting model combines predictive adaptability with mechanistic interpretability, rather than achieving accuracy through increasing neural-network complexity alone. More broadly, these results suggest a route toward physical models that can not only estimate uncertain parameters, but also recognize when their existing formulation is incomplete, identify the physical origin of persistent discrepancies, and progressively incorporate new mechanism representations. Such capability provides a general foundation for self-evolving scientific models in complex dynamical systems where governing knowledge is necessarily incomplete.

\backmatter

\bmhead{Acknowledgements}

This work was supported in part by A*STAR under its MTC Programmatic
(Award M23L9b0052) and MTC Individual Research Grants (IRG)
(Award M23M6c0113), and by the National Research Foundation Singapore
and DSO National Laboratories under the AI Singapore Programme
(AISG Award No. AISG2-GC-2023-006). The authors gratefully acknowledge Prof. Alex Yan from Nanyang Technological University for providing the experimental data used in this study.

\section*{Declarations}

\bmhead{Competing interests}

The authors declare no competing interests.

\bmhead{Ethics approval and consent to participate}

Not applicable.

\bmhead{Consent for publication}

Not applicable.

\bmhead{Data availability}

The battery ageing data used in this study are publicly available from the dataset reported by Severson et al. \cite{Severson2019}. All data supporting the findings of this study were derived from this publicly available dataset.

\bmhead{Materials availability}

Not applicable.

\bmhead{Code availability}

The code supporting the findings of this study is available from the
corresponding author upon reasonable request.

\bmhead{Author contributions}

W.L. conceived the study, developed the methodology and computational framework,
performed the numerical investigation and data analysis, prepared the figures,
and drafted the manuscript. W.Z. contributed to the conception of the study,
supervised the research, acquired funding, and reviewed and edited the manuscript.
Both authors discussed the results and approved the final manuscript. B. J. conducted the physical experiments and proposed the dataset.

\begin{appendices}

\section{Supplementary}

\subsection{Detailed formulation of the Awareness-enabled Associative Physics Network}
\label{secA1}

The main text presents only the governing dynamics of the A2PN, including the residual-driven awareness dynamics,
mechanism competition, memory consolidation, and the evolution of the
discovered degradation source. This appendix provides the detailed
definitions of the intermediate physical quantities used in those governing
equations.

In particular, the quantities introduced below define how the residual
generated by the baseline physical model is translated into
awareness-induced physical perturbations, operator-level competition
evidence, consolidated memory, and ultimately the additional degradation
source $j_{\mathrm{add}}$.

\subsubsection{Residual-driven awareness and physical-state activation}
\label{secA1_awareness}

Given in the main part of the article, the baseline physical model and the associated residual are written as

\begin{equation}
\widehat{\mathbf{y}}_t
=
\mathcal{G}
\left(
\mathbf{x}_t;
\boldsymbol{\theta}_0
\right),
\qquad
\mathbf{r}_t
=
\mathbf{y}_t-\widehat{\mathbf{y}}_t ,
\label{eq:physical_residual}
\end{equation}

Furthermore, the residual is first transformed into a distributed awareness state over the
physical domain according to

\begin{equation}
\frac{\mathrm{d} A_i}{\mathrm{d} t}
=
-\lambda_A A_i
+
\eta_V S_i^{(V)}
\left|r_t^{(V)}\right|
+
D_A
\sum_{j\in\mathcal{N}(i)}
\left(
A_j-A_i
\right),
\label{eq:awareness_dynamics}
\end{equation}

As introduced in Eq.~\eqref{eq:physical_residual}, the discrepancy between
the measured and model-predicted observables is represented by the residual
$\mathbf{r}_t$. In the present implementation, the voltage residual
$r_t^{(V)}$ is used as the primary feedback signal for the A2PN.

The spatial evolution of the corresponding awareness state $A_i$ is governed
by Eq.~\eqref{eq:awareness_dynamics}. Here, $S_i^{(V)}$ denotes the
sensitivity of physical node $i$ to the voltage observable and therefore
determines how strongly the voltage residual excites the local awareness.
The quantities $\lambda_A$, $\eta_V$, and $D_A$ control awareness decay,
residual-driven excitation, and local propagation between neighbouring
physical nodes, respectively.

Before the awareness state participates in mechanism identification, it is
normalized as

\begin{equation}
    \overline{A}_i
    =
    \frac{
        A_i
    }{
        Q_{0.9}(\mathbf{A})+\varepsilon
    },
    \label{eq:app_normalized_awareness}
\end{equation}

where $Q_{0.9}(\mathbf{A})$ denotes the 90th percentile of the node-wise
awareness distribution and $\varepsilon$ is a small numerical constant used
to avoid numerical singularities.

The awareness state is then projected back onto the physical state rather
than being directly treated as an empirical correction. For the concentration
field considered here,

\begin{equation}
    c_i^{*}
    =
    \operatorname{clip}
    \left(
        c_i
        +
        \Lambda_c \overline{A}_i,
        c_{\min},
        c_{\max}
    \right),
    \label{eq:app_awareness_state}
\end{equation}

where $c_i$ and $c_i^{*}$ denote the original and awareness-perturbed physical
states, respectively, $\Lambda_c$ controls the perturbation magnitude, and
$c_{\min}$ and $c_{\max}$ define the physically admissible range.

The corresponding physical-state variation is

\begin{equation}
    \Delta c_i^{A}
    =
    c_i^{*}-c_i.
    \label{eq:app_delta_c}
\end{equation}

To quantify whether this perturbation is sufficiently pronounced to activate
the subsequent mechanism competition, the normalized perturbation magnitude
is defined as

\begin{equation}
    z_i
    =
    \frac{
        \left|\Delta c_i^{A}\right|
    }{
        Q_{0.9}
        \left(
            |\Delta\mathbf{c}^{A}|
        \right)
        +
        \varepsilon
    },
    \label{eq:app_activation_z}
\end{equation}

and the corresponding activation gate is

\begin{equation}
    g_i
    =
    \frac{
        z_i
    }{
        z_i+\tau_g
    },
    \label{eq:app_activation_gate}
\end{equation}

where $\tau_g$ controls the activation threshold.

Importantly, Eqs.~\eqref{eq:app_awareness_state}--\eqref{eq:app_activation_gate}
do not impose any additional interface-specific amplification. The resulting
spatial activation is therefore determined by the residual-driven awareness
state and the predefined topology of the physical model.

\subsubsection{Physical operator vocabulary and competition evidence}
\label{secA1_operator}

The mechanism competition described by
Eq.~\eqref{eq:competition_dynamics} operates within a predefined physical
operator vocabulary rather than an unconstrained functional space. 
\begin{equation}
\frac{\mathrm{d} p_{i,k}}{\mathrm{d} t}
=
\alpha_p g_i S_{i,k}
-
\beta_p p_{i,k}
-
\chi_p p_{i,k}
\sum_{\substack{m\in\mathcal{K}\\m\neq k}}
p_{i,m},
\label{eq:competition_dynamics}
\end{equation}
In the present implementation,

\begin{equation}
    \mathcal{K}
    =
    \{
        \mathrm{diffusion},
        \mathrm{kinetic},
        \mathrm{ohmic},
        \mathrm{side}
    \}.
    \label{eq:app_operator_vocabulary}
\end{equation}

For each physical node $i$ and candidate mechanism $k$, the response of the
corresponding physical operator to the awareness-induced perturbation is
evaluated as

\begin{equation}
    \Delta F_{i,k}^{A}
    =
    F_{i,k}
    \left(
        \mathbf{c}^{*}
    \right)
    -
    F_{i,k}
    \left(
        \mathbf{c}
    \right).
    \label{eq:app_operator_variation}
\end{equation}

The resulting competition evidence is defined by the normalized magnitude of
this operator variation,

\begin{equation}
    S_{i,k}
    =
    \operatorname{Norm}
    \left(
        \left|
            \Delta F_{i,k}^{A}
        \right|
    \right).
    \label{eq:app_operator_evidence}
\end{equation}

Accordingly, the four candidate channels are evaluated as

\begin{align}
    \Delta F_{i,\mathrm{diff}}^{A}
    &=
    F_{i,\mathrm{diff}}
    (\mathbf{c}^{*})
    -
    F_{i,\mathrm{diff}}
    (\mathbf{c}),
    \nonumber\\
    \Delta F_{i,\mathrm{kin}}^{A}
    &=
    F_{i,\mathrm{kin}}
    (\mathbf{c}^{*})
    -
    F_{i,\mathrm{kin}}
    (\mathbf{c}),
    \nonumber\\
    \Delta F_{i,\mathrm{ohm}}^{A}
    &=
    F_{i,\mathrm{ohm}}
    (\mathbf{c}^{*})
    -
    F_{i,\mathrm{ohm}}
    (\mathbf{c}),
    \nonumber\\
    \Delta S_{i,\mathrm{side}}^{A}
    &=
    S_{i,\mathrm{side}}
    (\mathbf{c}^{*})
    -
    S_{i,\mathrm{side}}
    (\mathbf{c}).
    \label{eq:app_four_operator_variations}
\end{align}

The operator vocabulary is constrained by the original electrochemical domain. For example, kinetic operators are defined only within electrode domains, whereas the side-reaction candidate is restricted to the anode domain. No manually imposed anode--separator-interface weighting is introduced.

The competition-driving term appearing in
Eq.~\eqref{eq:competition_dynamics} can therefore be written as

\begin{equation}
    P_{i,k}^{A}
    =
    S_{i,k}
    =
    \operatorname{Norm}
    \left(
        \left|
            F_{i,k}(\mathbf{c}^{*})
            -
            F_{i,k}(\mathbf{c})
        \right|
    \right).
    \label{eq:app_competition_input}
\end{equation}

Thus, the candidate mechanism selected by the competition dynamics is
determined by the operator response induced by the residual-driven physical
perturbation, rather than by an externally imposed mechanism prior.

\subsubsection{Memory activation and cross-battery consolidation}
\label{secA1_memory}

The transient competition state $p_{i,k}$ is converted into a persistent mechanism-resolved memory $h_{i,k}$ through the dynamics given in Eq.~\eqref{eq:memory_dynamics}. 
\begin{equation}
\frac{\partial h_{i,k}}{\partial t}
=
-\lambda_h h_{i,k}
+
\eta_h p_{i,k}
+
D_h
\sum_{j\in\mathcal{N}(i)}
\left(
h_{j,k}-h_{i,k}
\right),
\label{eq:memory_dynamics}
\end{equation}
To determine whether a consolidated memory is
sufficiently strong to represent an active mechanism, the corresponding
activation is defined as

\begin{equation}
    a_{i,k}
    =
    \sigma
    \left(
        \frac{
            h_{i,k}-h_k^{\mathrm{th}}
        }{
            w_k
        }
    \right),
    \label{eq:app_mechanism_activation}
\end{equation}
where $\sigma(\cdot)$ denotes the sigmoid function,
$h_k^{\mathrm{th}}$ is the activation threshold of mechanism $k$, and $w_k$
controls the transition width.

During training, the local A2PN states evolve over the cycles of an individual
battery. After each battery-level update, the resulting local memory is
incorporated into a slower cross-battery memory according to

\begin{equation}
    H_{i,k}^{(u)}
    =
    (1-\rho)
    H_{i,k}^{(u-1)}
    +
    \rho
    h_{i,k}^{(u)},
    \label{eq:app_cross_battery_memory}
\end{equation}
where $u$ denotes the battery-level update index and $\rho$ is the
cross-battery memory-writing rate.

This two-timescale memory structure prevents a transient response from a
single battery from being immediately interpreted as a persistent degradation
mechanism. Instead, a mechanism becomes progressively consolidated when
similar physical evidence is repeatedly observed across training batteries.

\subsubsection{Formation of the spatially resolved missing degradation source}
\label{sec:missing_source}

Once the side-like mechanism memory has been consolidated, it is converted
into a spatially resolved additional degradation source. The local source
evidence at node $i$ is defined as

\begin{equation}
q_i
=
\left[
H_{i,\mathrm{side}}
\,a_{i,\mathrm{side}}
\,g_i
\right]_{+},
\label{eq:local_side_evidence}
\end{equation}
where $[\cdot]_{+}$ denotes the non-negative part. The source candidate is
restricted to the physically admissible side-reaction domain
$\Omega_{\mathrm{side}}$, such that $q_i=0$ for
$i\notin\Omega_{\mathrm{side}}$.

The normalized node-wise evidence is

\begin{equation}
w_i
=
\frac{q_i}
{\displaystyle
\sum_{j\in\Omega_{\mathrm{side}}} q_j+\varepsilon},
\qquad
i\in\Omega_{\mathrm{side}},
\label{eq:aggregation_weight}
\end{equation}

with $w_i=0$ outside $\Omega_{\mathrm{side}}$.

The overall strength of the discovered missing-source memory is obtained as

\begin{equation}
M_{\delta f}
=
\operatorname{clip}
\left(
\frac{
\displaystyle
\sum_{i\in\Omega_{\mathrm{side}}}
w_i H_{i,\mathrm{side}}
}{
H_{\mathrm{ref}}
},
0,1
\right),
\label{eq:global_source_memory}
\end{equation}
where $H_{\mathrm{ref}}$ is a memory-normalization constant.

To separate the spatial organization of the discovered mechanism from its
overall magnitude, the normalized spatial source profile is defined as

\begin{equation}
\phi_i
=
N_{\mathrm{side}} w_i,
\qquad
i\in\Omega_{\mathrm{side}},
\label{eq:source_spatial_profile}
\end{equation}
where $N_{\mathrm{side}}$ is the number of physical nodes in the admissible
side-reaction domain. This normalization gives the spatial profile a unit
mean over the admissible domain, so that $M_{\delta f}$ retains the meaning
of the overall source magnitude.

The additional degradation source acting at physical node $i$ is therefore

\begin{equation}
j_{\mathrm{add},i}(n)
=
\phi_i
M_{\delta f}
\xi_{\alpha}(n),
\qquad
i\in\Omega_{\mathrm{side}},
\label{eq:jadd_memory}
\end{equation}

and

\begin{equation}
j_{\mathrm{add},i}(n)=0,
\qquad
i\notin\Omega_{\mathrm{side}}.
\end{equation}

Here, $\phi_i$ determines where the discovered source acts, $M_{\delta f}$ determines its consolidated magnitude, and $\xi_{\alpha}(n)$ describes its cycle-dependent evolution. No interface-specific spatial weighting is imposed. Consequently, the non-uniform localization of $j_{\mathrm{add},i}$ within the admissible anode domain is inherited directly from the mechanism-resolved memory formed by the A2PN.

\subsection{Identification of the dynamics of the discovered degradation source}
\label{secA2}

After a persistent missing-source memory has been established, its temporal
evolution is described in the main text by the fractional-order dynamics

\begin{equation*}
    D_n^{\alpha}j_{\mathrm{add}}=C,
    \qquad
    \alpha\in[0,4],
\end{equation*}

as given in Eq.~\eqref{eq:fractional_source_dynamics}. Here,
$D_n^{\alpha}$ denotes the effective fractional-order derivative with respect
to cycle number $n$, while $\alpha$ determines the long-term morphology of the
discovered degradation source.

For a candidate value of $\alpha$, the corresponding source shape is generated
recursively from

\begin{equation}
    \widetilde{j}_0^{(\alpha)}
    =
    1,
    \qquad
    \widetilde{j}_k^{(\alpha)}
    =
    \widetilde{j}_{k-1}^{(\alpha)}
    \frac{k+\alpha}{k},
    \qquad
    k\geq1,
    \label{eq:app_fractional_recurrence}
\end{equation}

and normalized according to

\begin{equation}
    j_k^{(\alpha)}
    =
    \frac{
        \widetilde{j}_k^{(\alpha)}
    }{
        \sum_{\ell}
        \widetilde{j}_{\ell}^{(\alpha)}
    }.
    \label{eq:app_fractional_normalization}
\end{equation}

The source amplitude is determined for each candidate source morphology,
whereas the fractional order $\alpha$ is identified from the long-term SoH
trajectory. The corresponding prediction error is

\begin{equation}
    e(n;\alpha)
    =
    \operatorname{SoH}_{\mathrm{pred}}(n;\alpha)
    -
    \operatorname{SoH}_{\mathrm{true}}(n).
    \label{eq:app_soh_error}
\end{equation}

To account for both the absolute degradation trajectory and its long-term
morphology, the identification objective is written as

\begin{align}
    J_{\mathrm{SoH}}(\alpha)
    ={}&
    w_0
    \left\|
        e
    \right\|_2^2
    +
    w_1
    \left\|
        \Delta e
    \right\|_2^2
    +
    w_2
    \left\|
        \Delta^2 e
    \right\|_2^2
    \nonumber\\
    &+
    w_3
    \left\|
        e_{\mathrm{late}}
    \right\|_2^2
    +
    w_4 e_N^2,
    \label{eq:app_soh_objective}
\end{align}

where the five terms quantify the full-trajectory error, slope mismatch,
curvature mismatch, late-stage error, and terminal-cycle error, respectively.
The coefficients $w_0$--$w_4$ determine their relative contributions.

Because the physical closure contains numerical operators for which a closed
analytical derivative is not used, the gradient with respect to $\alpha$ is
evaluated using a central finite difference,

\begin{equation}
    \frac{
        \partial J_{\mathrm{SoH}}
    }{
        \partial\alpha
    }
    \approx
    \frac{
        J_{\mathrm{SoH}}
        (\alpha+\varepsilon_{\alpha})
        -
        J_{\mathrm{SoH}}
        (\alpha-\varepsilon_{\alpha})
    }{
        2\varepsilon_{\alpha}
    },
    \label{eq:app_alpha_gradient}
\end{equation}

where $\varepsilon_{\alpha}$ denotes the finite-difference interval.

The fractional order is subsequently updated as

\begin{equation}
    \alpha^{(u+1)}
    =
    \operatorname{clip}
    \left(
        \alpha^{(u)}
        -
        \lambda_{\alpha}
        \frac{
            \partial J_{\mathrm{SoH}}
        }{
            \partial\alpha
        },
        0,
        4
    \right),
    \label{eq:app_alpha_update}
\end{equation}

where $\lambda_{\alpha}$ is the update rate and $u$ denotes the optimization
iteration. The constraint $\alpha\in[0,4]$ is identical to that imposed in
Eq.~\eqref{eq:fractional_source_dynamics}. A momentum term may additionally
be introduced in the numerical implementation to suppress oscillatory
battery-to-battery updates.

\subsubsection{Definition of the residual reduction fraction}

To quantify how effectively a candidate physical mechanism explains the model
mismatch under controlled electrochemical perturbations, we define the
\textit{residual reduction fraction} (RRF). For a candidate mechanism $k$,
the RRF is calculated as

\begin{equation}
\mathrm{RRF}_{k}
=
1-
\frac{\mathrm{RMSE}^{\mathrm{corr}}_{k}}
{\mathrm{RMSE}^{\mathrm{nom}}},
\label{eq:RRF}
\end{equation}

where $\mathrm{RMSE}^{\mathrm{nom}}$ denotes the voltage error between the
hidden physical response and the nominal model,

\begin{equation}
\mathrm{RMSE}^{\mathrm{nom}}
=
\sqrt{
\frac{1}{N}
\sum_{n=1}^{N}
\left(
V^{\mathrm{true}}_{n}
-
V^{\mathrm{nom}}_{n}
\right)^2
},
\label{eq:RMSE_nom}
\end{equation}

and $\mathrm{RMSE}^{\mathrm{corr}}_{k}$ is the remaining voltage error after
correcting only candidate mechanism $k$,

\begin{equation}
\mathrm{RMSE}^{\mathrm{corr}}_{k}
=
\sqrt{
\frac{1}{N}
\sum_{n=1}^{N}
\left(
V^{\mathrm{true}}_{n}
-
V^{\mathrm{corr},k}_{n}
\right)^2
}.
\label{eq:RMSE_corr}
\end{equation}

Here, $V^{\mathrm{true}}$ represents the response generated with the controlled
physical abnormality, $V^{\mathrm{nom}}$ is the response of the unperturbed
nominal model, $V^{\mathrm{corr},k}$ is the response obtained after adjusting
only candidate mechanism $k$, and $N$ is the number of voltage samples.
Accordingly, $\mathrm{RRF}_{k}=1$ indicates complete removal of the original
model mismatch, whereas $\mathrm{RRF}_{k}=0$ indicates that the candidate
mechanism provides no reduction in the residual. Negative values indicate that
the candidate correction further increases the mismatch.

The RRF is therefore a direct measure of the fraction of the original model
error that can be removed through a mechanism-specific physical correction. It
should not be interpreted as a classification probability. Under a controlled
perturbation, the candidate mechanism producing the largest RRF provides the
strongest physical explanation of the imposed model abnormality.

\subsection{Supplementary figures}
\label{sec2}

\begin{figure}[!htbp]
\centering
\includegraphics[width=1\textwidth]{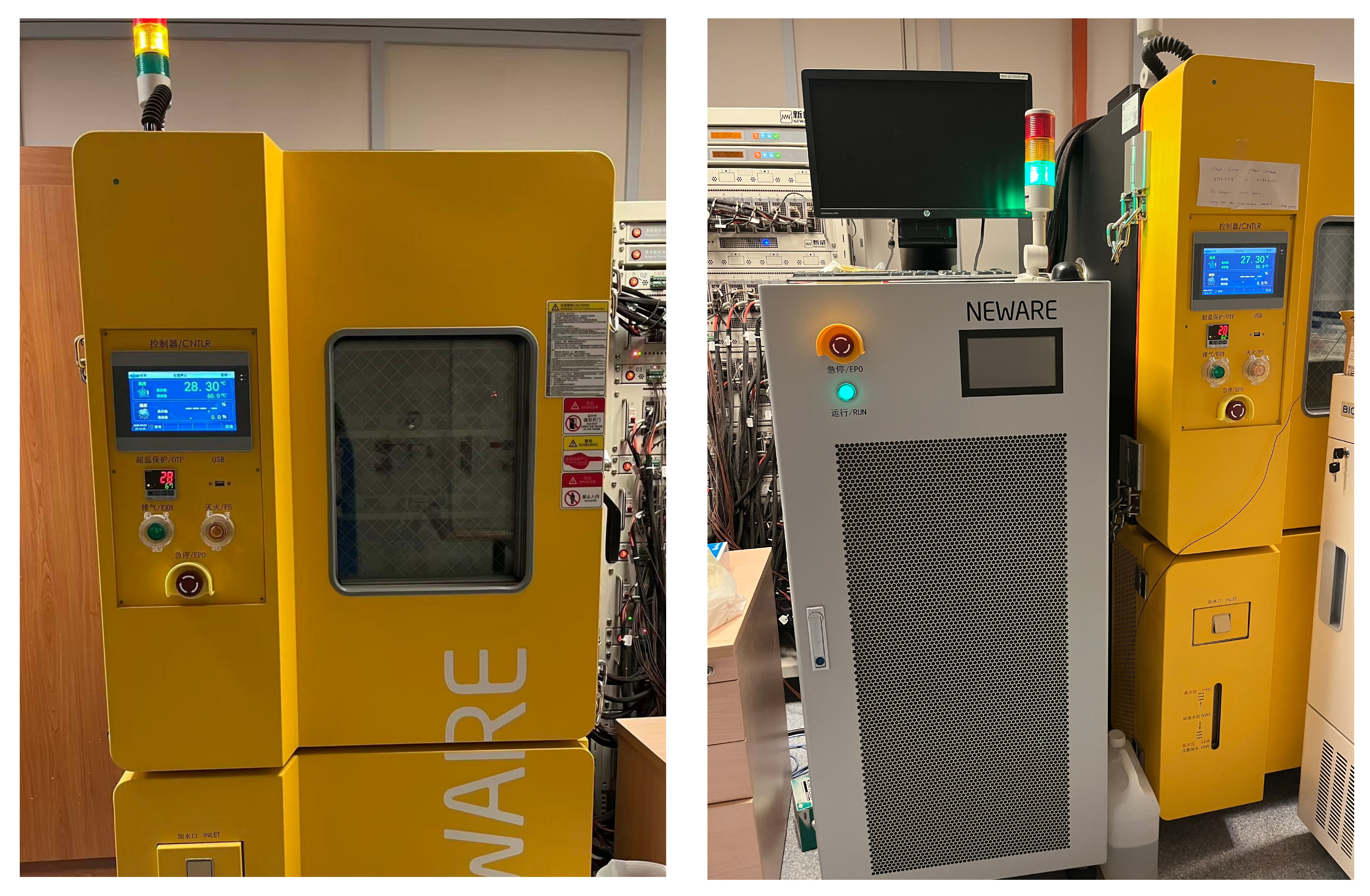}
\caption{The thermostat for the degradation test to control the ambient temperatures.}
\label{Mechanism_PB}
\end{figure}

\newpage
\begin{figure}[!htbp]
\centering
\includegraphics[width=1\textwidth]{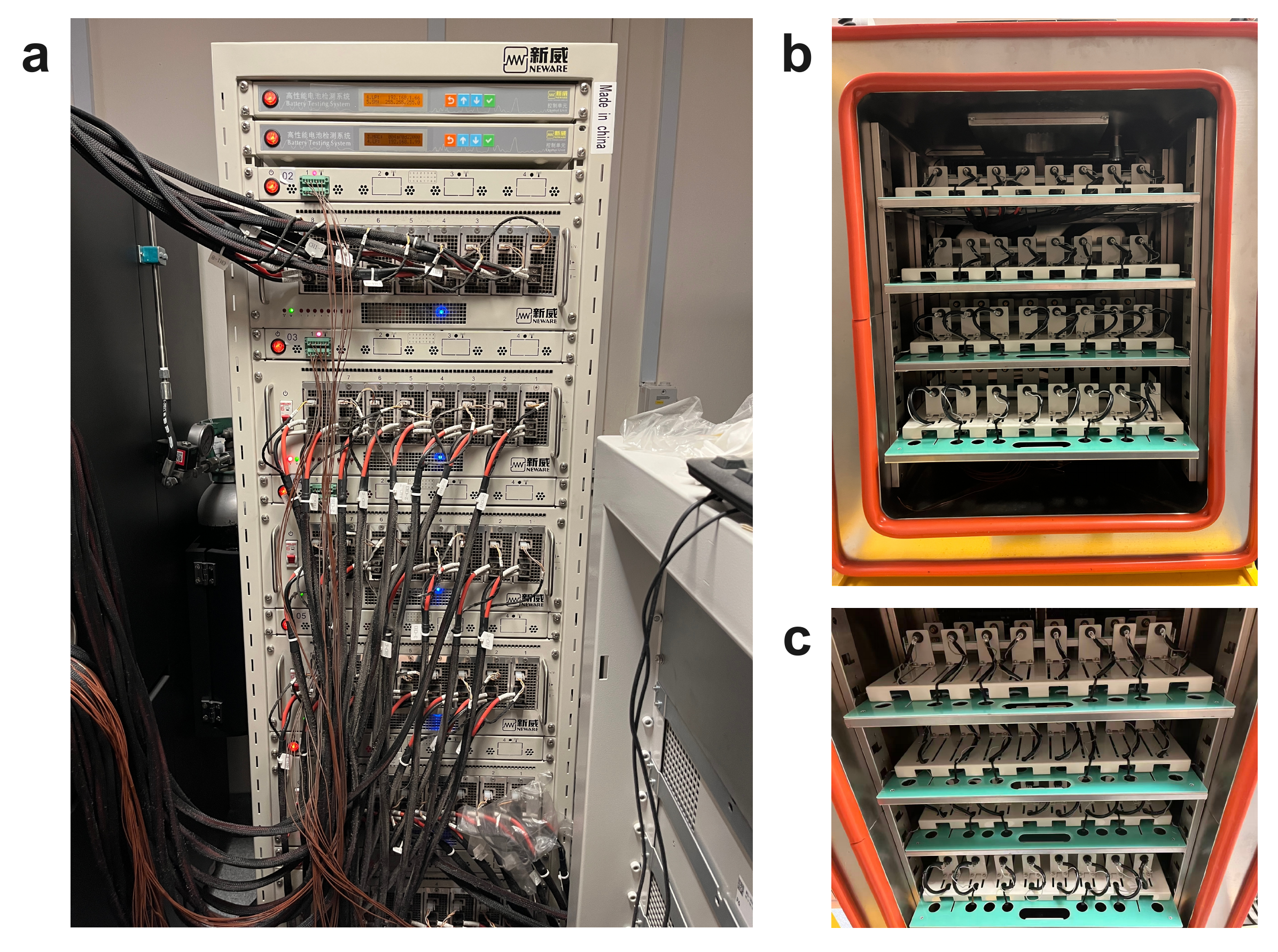}
\caption{The Neware battery tester for controlling the charge and discharge profiles in every cycle. \textbf{a,} Multi-channel battery cycler used for charge–discharge testing. \textbf{b,} Battery cell fixtures arranged inside the temperature-controlled chamber. \textbf{c,} Close-up view of the cell holders and electrical connections.}
\label{Mechanism_PB}
\end{figure}

\begin{figure}[!htbp]
\centering
\includegraphics[width=1\textwidth]{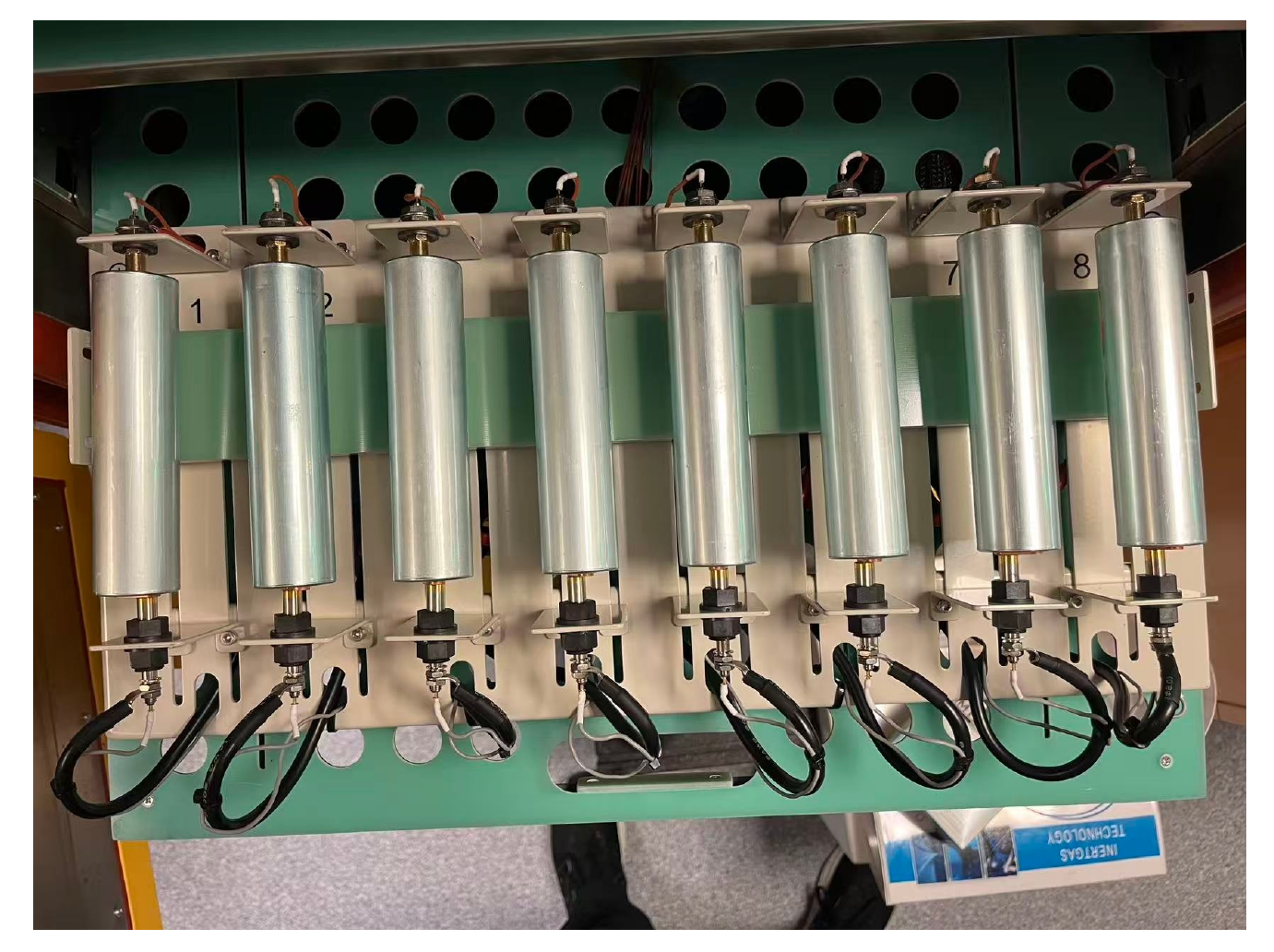}
\caption{15Ah LFP batteries for degradation test}
\label{Mechanism_PB}
\end{figure}

\begin{figure}[!htbp]
\centering
\includegraphics[width=1\textwidth]{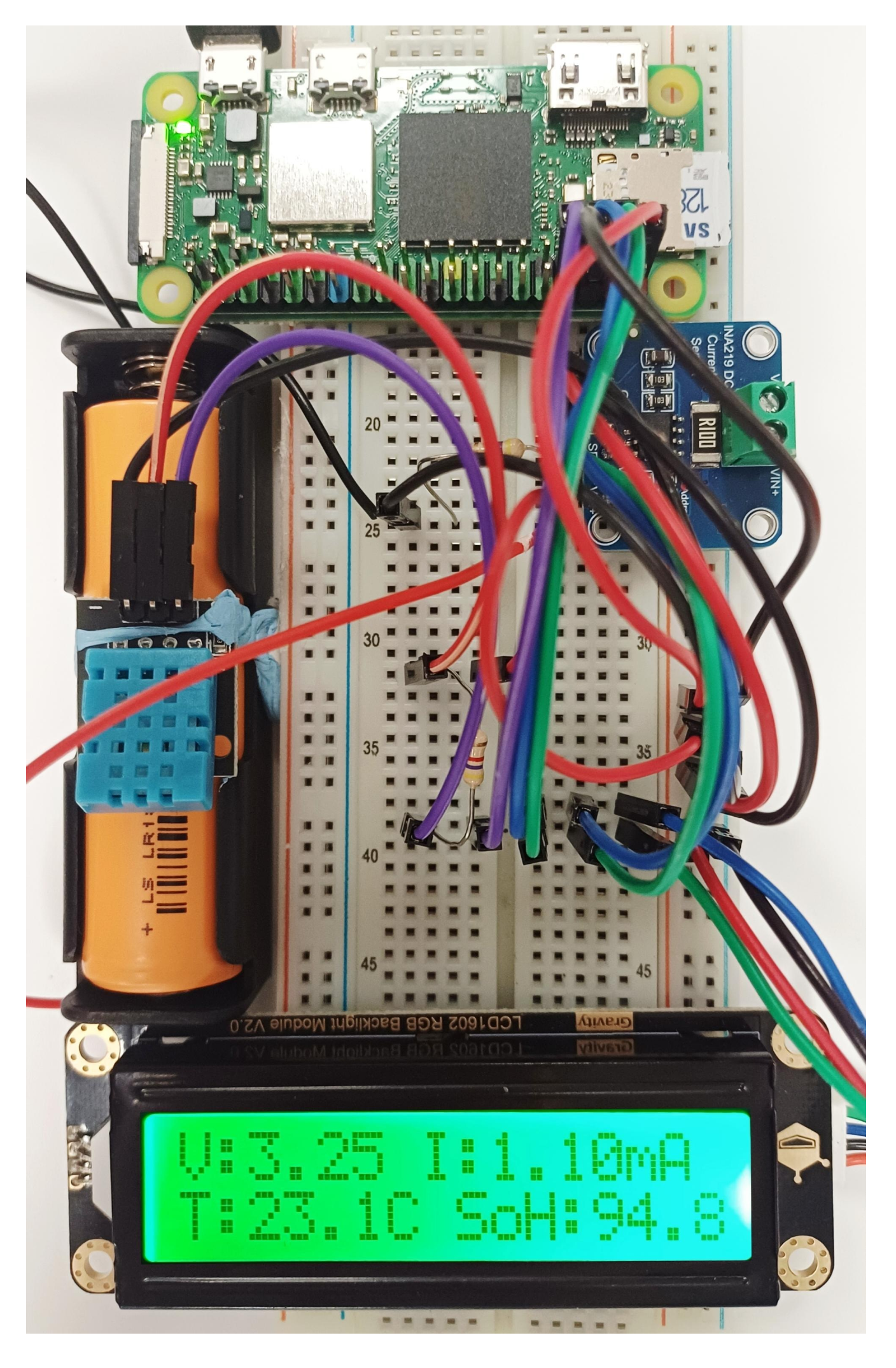}
\caption{The edge device to validate the deployment capability of the A2PN}
\label{Mechanism_PB}
\end{figure}
\clearpage

\end{appendices}


\bibliography{sn-bibliography}

\end{document}